\documentclass{article}

\usepackage{xcolor}
\definecolor{cvprblue}{rgb}{0.21,0.49,0.74}

\usepackage[pagebackref=false,breaklinks=true,colorlinks,bookmarks=false,citecolor=cvprblue, linkcolor=cvprblue]{hyperref}

 \usepackage[main, final]{neurips_2026}

\usepackage[utf8]{inputenc} 
\usepackage[T1]{fontenc}    
\usepackage{url}            
\usepackage{booktabs}       
\usepackage{amsfonts}       
\usepackage{nicefrac}       
\usepackage{microtype}      
\usepackage[table]{xcolor}  
\usepackage{graphicx}

\usepackage{amsmath}
\usepackage{amssymb}
\usepackage{mathtools}
\usepackage{amsthm}
\usepackage{makecell}
\usepackage{tablefootnote}
\usepackage[textsize=tiny]{todonotes}
\usepackage{algorithmic}
\usepackage{pifont}

\title{Masked Generative Pretraining Improves Cross-Dataset Transfer in Pixel-Space Diffusion}

 \author{
    Shu Wei\thanks{Work done during an internship at AMAP.}
    \quad Jiachen Lei
    \quad Jiahong Wu\thanks{Corresponding author.}
    \quad Xiangxiang Chu
    \\[0.5em]
    AMAP, Alibaba Group
}

\begin{document}
\maketitle

\begin{abstract}
Pixel-space diffusion models have recently seen a revival in image generation, yet their training remains less efficient than that of their latent-space counterparts.
Existing methods reduce this cost by equipping diffusion models with external representations from clean images.
In contrast, representation consistency training, a new generative pretraining paradigm, stands out as it eliminates the need for any off-the-shelf semantic encoders.
It proposes pretraining the diffusion model to simultaneously capture meaningful visual semantics from clean images while aligning them with data points across various noise levels.
Nevertheless, its training depends on contrastive learning with hand-crafted augmentations. 
These augmentations impose predefined invariances during pretraining, potentially limiting model performance when transferred to downstream target distributions that substantially deviate from the pretraining manifold.
To address this, we propose Masked Pixel-space Generative Pretraining (MPG), an augmentation-free framework based on masked image modeling. MPG trains the encoder to recover masked image regions and aligns the resulting predictions across different noise levels. 
Under the same architectures and fine-tuning settings, MPG produces better generation performance across seven downstream datasets, while retaining competitive generation quality on ImageNet-256. 
Further analyses show that MPG exhibits weaker invariance to hand-crafted augmentations and better preserves its pretrained representation geometry during downstream fine-tuning.
These results suggest masked generative pretraining as a practical alternative for training pixel diffusion models.
\end{abstract}

\begin{figure}[th]
  \centering
  \includegraphics[width=\textwidth]{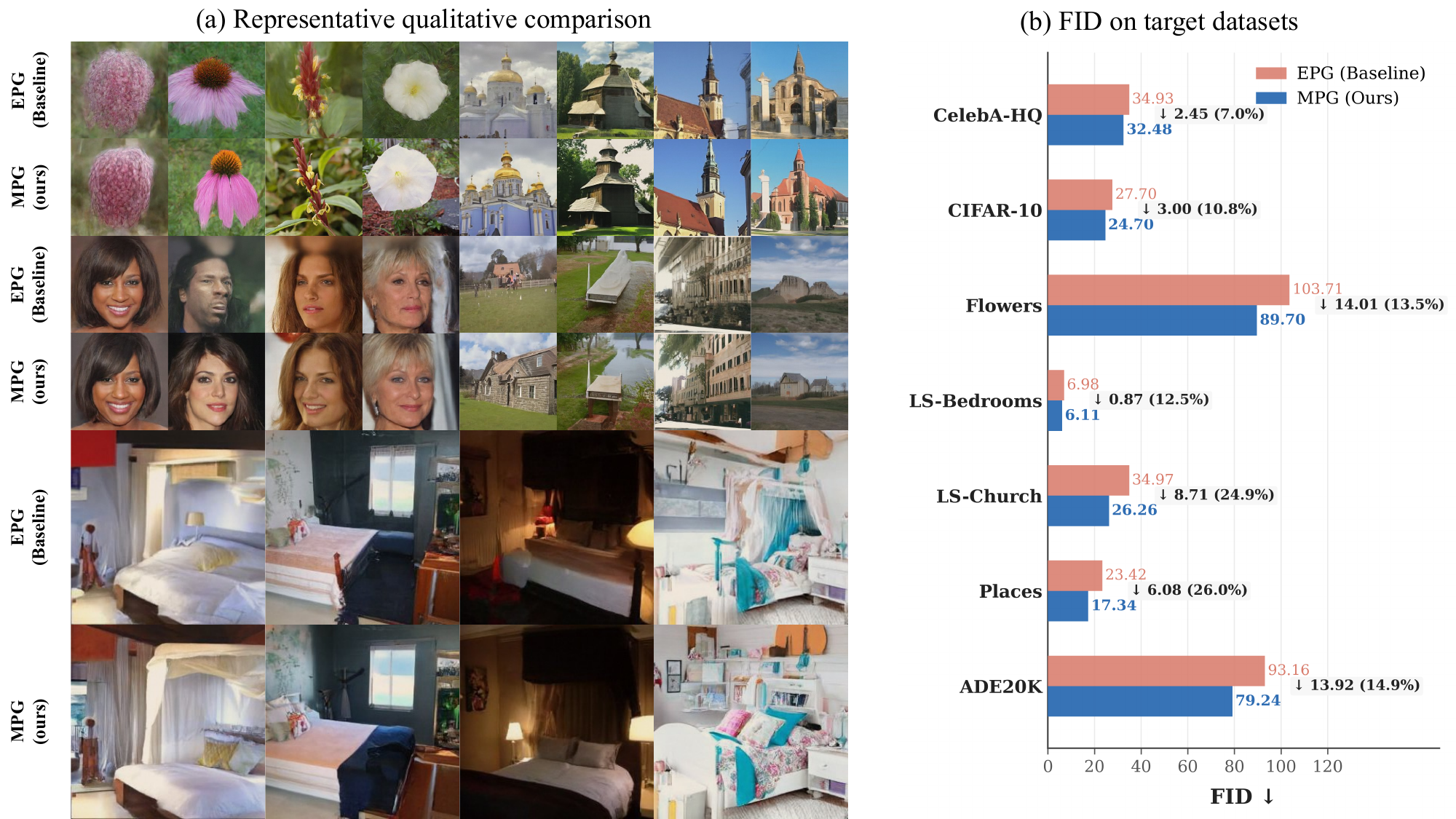}
  \caption{ \textbf{MPG enables robust cross-dataset transfer for pixel-space diffusion.} (a) Representative qualitative comparisons between EPG and MPG across diverse target domains. Note: Images are scaled down for layout purposes.
  (b) FID comparison on all seven target datasets. }
  \label{fig:teaser}
\end{figure}

\section{Introduction}
Driven by substantial improvements in training efficiency, pixel-space diffusion models~\citep{li2025back, chen2025pixelflow, hoogeboom2025sid2, hoogeboom2023simple, lei2025advancing} have experienced a significant revival.
While some recent works focus on exploring novel architectures objectives~\citep{ma2025deco, yu2025pixeldit, wang2025pixnerd} or intermediate representation supervision~\citep{yu2025pixeldit, ma2025deco, wang2025pixnerd, lei2025advancing}, others~\citep{lei2025advancing} demonstrate the efficacy of pretraining diffusion models by enforcing representation consistency across noise levels before fine-tuning diffusion models under standard denoising training settings. The pretraining is termed as Representation Consistency Training.
This pretrain-finetune paradigm allows a single pretrained encoder to be repeatedly fine-tuned for various downstream generative tasks, significantly improving both convergence speed and generation performance.

However, its contrastive pretraining objective relies heavily on data pairs constructed through hand-crafted augmentations, which impose predefined invariances on the learned representations.
Unlike discriminative representation learning, generative modeling requires not only high-level semantics but also fine-grained visual appearance, such as texture and color.
These augmentation-induced invariances may suppress visual details important for downstream generation, particularly when target distributions differ substantially from the pretraining distribution~\citep{he2020momentum, chen2020simple, lee2021augself}.

To address this limitation, we revisit the pretraining objective itself and propose Masked Pixel-space Generative Pretraining (MPG).  
During pretraining, the model learns to reconstruct masked image regions while enforcing consistent clean-image predictions across adjacent noise levels using masked noisy samples that share the same underlying image and noise realization.
This dual objective encourages the model to capture low-level image details, while ensuring representation consistency along the PF ODE trajectory. 
During generative fine-tuning, we discard the lightweight decoder for masked image modeling and replace it with a randomly initialized higher-capacity decoder, while retaining the pretrained encoder.
To validate this design, we pretrain our model on ImageNet-256~\citep{deng2009imagenet} and conduct extensive transferring experiments on seven downstream datasets that exhibit significant distribution shifts from the pretraining domain. 
As summarized in Figure \ref{fig:teaser}, these results demonstrate the superior transferability of MPG.

Meanwhile, to better understand the representations underlying MPG's improved transferability, we conduct complementary analyses of augmentation invariance and representation changes during downstream fine-tuning. Using patch-level CKNNA, we find that MPG exhibits weaker invariance to hand-crafted augmentations and better preserves its pretrained representation geometry across seven downstream datasets compared with augmentation-based pretraining. 
To further characterize the pretraining dynamics, we introduce Noise-Consistency CKNNA (NC-CKNNA) as a diagnostic complementary to linear probing, evaluating the consistency of local representation geometry across noise levels. Together, these analyses provide further insights into the representation properties associated with MPG's improved transferability.

Our contributions are summarized as follows:

\begin{itemize}
    \item We propose MPG, an augmentation-free framework that combines masked image modeling with representation consistency training that significantly benefits model transferability. 

    \item We analyze MPG's transferability through augmentation invariance and pretrain-to-finetune representation drift, and introduce NC-CKNNA as an auxiliary diagnostic of representation consistency across noise levels.
    
    \item Through rigorous controlled evaluations across seven diverse downstream datasets, we demonstrate that MPG significantly improves transfer performance by eliminating the need of hand-crafted augmentation design. Furthermore, alongside these gains, MPG delivers competitive source-domain generation performance on ImageNet-256.
\end{itemize}

\section{Related Works}
\paragraph{Pixel-space diffusion models.}
Recent work has revived pixel-space generation and narrowed the efficiency and performance gap against latent-space diffusion models~\citep{rombach2022high} by improving training recipes~\citep{chen2023importance,kingma2023understanding,hoogeboom2023simple,hoogeboom2025sid2, yu2026elucidating} and developing efficiency-oriented architectures. Innovations range from computation-reducing designs like RINs~\citep{jabri2023scalable} and the dual-path PixelDiT~\citep{yu2025pixeldit}, to detail-preserving mechanisms such as the neural-field heads in PixNerd~\citep{wang2025pixnerd} and frequency decoupling in DeCo~\citep{ma2025deco}. The landscape is further diversified by hybrid flow-based or autoregressive formulations~\citep{tschannen2024jetformer,chen2025pixelflow,zheng2025farmer,xu2025scalar,jin2025scar}.
\citet{li2025back} show that even a minimalist large-patch image Transformer predicting clean pixels can be surprisingly strong without auxiliary losses or pretraining. This design philosophy we also adopt in this work. 
These advances demonstrate that pixel-space generation is a viable alternative to latent diffusion. However, most of them are trained from scratch for a target distribution and primarily optimize source-domain sample quality. In contrast, our work studies a complementary question: whether a self-supervised Stage-I objective can produce an encoder that transfers more reliably when the downstream generative dataset changes.

\paragraph{Representation learning for diffusion generation.}
A growing line of work shows that diffusion training can benefit from explicit representation learning~\citep{peebles2023scalable, ma2024sit}. \citet{yu2025representation} and \citet{leng2025repa} align diffusion features with representations from external self-supervised encoders~\citep{caron2021emerging}, thereby improving convergence and generation quality. 
REPA-E~\citep{leng2025repa} further extends this philosophy to an end-to-end framework by jointly optimizing the VAE and diffusion model via representation alignment for improved efficiency, while VA-VAE~\citep{yao2025reconstruction} aligns the tokenizer latent space with pretrained vision features to better structure high-dimensional latents, improving both reconstruction and downstream diffusion convergence.
Beyond generative training, pretrained diffusion models have also been leveraged as priors for downstream image restoration tasks, as demonstrated by LD-RPS~\citep{li2025ld}.
In contrast to methods relying on external teachers, \citet{stoica2025contrastive} and \citet{wang2025diffuse} impose auxiliary contrastive losses on predicted clean images or intermediate features, enforcing semantic structure without separate pretrained models.
\citet{lei2025advancing} pretrain a pixel-space diffusion encoder with contrastive semantic learning and representation consistency across noise levels, and then reuses the encoder for downstream generation. Instead of defining positive pairs through hand-crafted image augmentations, MPG uses masked reconstruction to learn visual structure and same-trajectory consistency to adapt the representation to diffusion noise levels.

\paragraph{Masked image modeling for transferable representations.}
Masked image modeling has become an effective self-supervised paradigm for vision representation learning~\citep{he2022masked,hu2026robustmaedrivennasmask}. 
Its generative variants have also been widely explored, including iterative masked-token prediction in MaskGIT~\citep{chang2022maskgit}, unified representation learning and synthesis in MAGE~\citep{li2023mage}, text-to-image generation in Muse~\citep{chang2023muse}, and masked Transformer diffusion in MaskDiT~\citep{zheng2023fast}. 
Similarly, USP \citep{chu2025usp} employs masked latent modeling
to initialize diffusion models for both image generation and
visual understanding, whereas our work focuses on pixel-space
pretraining for cross-dataset generative transfer.
Among them, MaskDiT is particularly related to our work because it introduces high-ratio patch masking into diffusion Transformer training. 
By using an asymmetric encoder--decoder architecture, MaskDiT lets the encoder process only visible noisy patches and employs a lightweight decoder to recover the full patch sequence, thereby reducing the computational cost of diffusion training. 
It further combines the standard denoising objective with an auxiliary masked-patch reconstruction task, showing that masking can be beneficial not only for representation learning but also for efficient diffusion model optimization.
Despite this architectural similarity, MPG differs from MaskDiT in both objective and usage. MaskDiT applies masking within source-domain diffusion training, with the primary goal of accelerating and improving the training efficiency of generative models. MPG uses masking in a separate self-supervised pretraining stage to learn a reusable encoder before generative fine-tuning. 

\section{Preliminaries}
\paragraph{Pixel-space diffusion.}
We follow the EDM-style variance-exploding parameterization~\citep{karras2022elucidating}. 
Given a clean image $x_0 \sim p_{\mathrm{data}}$ and Gaussian noise $\epsilon \sim \mathcal{N}(0,I)$, a noisy sample at noise level $t$ is constructed as
\begin{equation}
    x_t = x_0 + t\epsilon, \qquad t \in [\sigma_{\min}, \sigma_{\max}].
\end{equation}
A pixel-space denoiser is trained to predict the clean image from the noisy input, typically by minimizing
\begin{equation}
    \mathcal{L}_{\mathrm{diff}}
    =
    \mathbb{E}_{x_0,\epsilon,t}
    \left[
    \lambda(t)
    \left\|
    D_{\theta}(x_t,t)-x_0
    \right\|_2^2
    \right],
\end{equation}
where $\lambda(t)$ is a noise-dependent weighting function. 
Unlike latent diffusion models that operate after external image compression, pixel-space diffusion directly models images in RGB space, avoiding tokenizer-induced reconstruction errors but making optimization more computationally demanding.

\paragraph{Representation consistency training.}
In representation consistency training~\citep{lei2025advancing}, the adjacent noisy samples that share the same clean image of different noise levels are approximated~\citep{song2023consistency} via: 
\begin{equation}
    x_{t_n}=x_0+t_n\epsilon,
    \qquad
    x_{t_{n-1}}=x_0+t_{n-1}\epsilon .
     \label{eq:add_noise}
\end{equation}
Let $\{t_i\}_{i=0}^{K-1}$ denote the sequence of discrete noise levels used during pretraining, where $K$ represents the total number of noise scales and $t_0=\sigma_{\min}$ is the minimum noise level. For any adjacent pair where $t_{n-1} < t_n$, the two samples differ only in noise magnitude and share the same noise sampled from the standard Gaussian distribution.
This shared-noise coupling provides a teacher-free way to impose consistency between predictions or representations at adjacent noise levels.

Subsequently, the pretraining objective is formulated as:
\begin{equation}
    \mathcal{L}_{\mathrm{rc}}
    =
    \mathbb{E}
    \left[
    d
    \left(
    \Phi_{\theta}(x_{t_n},t_n),
    \Phi_{\mathrm{sg}(\theta)}(x_{t_{n-1}},t_{n-1})
    \right)
    \right],
\end{equation}
where $\Phi_{\theta}$ denotes the noise-conditioned encoder representation, $d(\cdot,\cdot)$ is a representation distance, and $\mathrm{sg}(\cdot)$ denotes stop-gradient. 
This paradigm shows that Stage-I representation learning can provide a useful initialization for pixel-space generation. 
Our work keeps the same pretrain--finetune setting, but replaces augmentation-based contrastive semantic learning with masked reconstruction and applies same-trajectory consistency to clean predictions on masked regions.

\begin{figure}[!t]
  \centering
  \includegraphics[width=\textwidth]{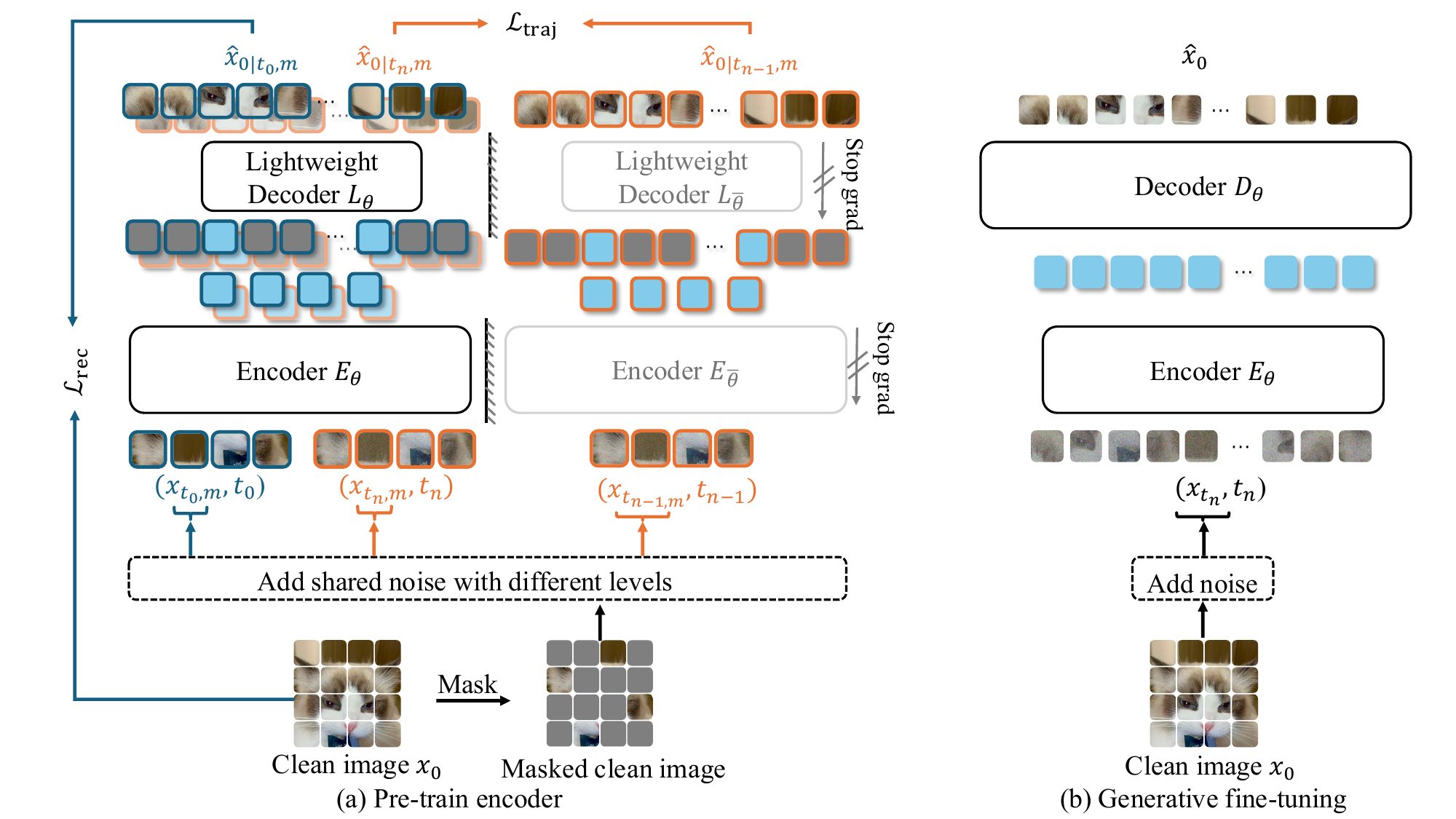}
  \caption{ \textbf{Method overview.}  (a) During pretraining, we learn semantic representations by reconstructing masked regions of the clean image with a masked-reconstruction loss $\mathcal{L}_{\rm rec}$, and further align the reconstructed outputs along the same ODE sampling trajectories with a masked-consistency loss $\mathcal{L}_{\rm traj}$. $\rm sg$ denotes the stop-gradient operation. (b) During generative fine-tuning, we discard the pretrained decoder and introduce a randomly initialized decoder that is depth-symmetric to the encoder but wider (i.e., with a larger latent dimension). We train the model end-to-end for diffusion generation. }
  \label{fig:modelgram}
\end{figure}

\section{Method}
\label{sec:method}
We formulate our diffusion model from the SDE perspective and adopt the notations in the preliminaries (EDM-style noise parameterization).
Our overall pipeline contains two stages: (i) self-supervised pretraining, and (ii) generative fine-tuning, as shown in Figure~\ref{fig:modelgram}. 

\subsection{Stage I: Self-supervised Pretraining}
\label{sec:pretrain}
\paragraph{Architecture.}
The pretraining network is an asymmetric ViT~\citep{dosovitskiy2021an} composed of an encoder $E_\theta$ and a lightweight decoder $L_\theta$.
Given a clean image $x_0 \in \mathbb{R}^{3\times H\times W}$, we divide it into non-overlapping $p\times p$ patches and obtain $N=HW/p^2$ patch tokens.
We construct noisy inputs as in Eq. \eqref{eq:add_noise}. During Stage-I pretraining, a random subset of $\rho N$ patch tokens is masked, where $\rho$ is the mask ratio.
The encoder receives only the visible $(1-\rho)N$ image tokens, together with a learnable \texttt{[CLS]} token and a noise-level token.
In the clean reconstruction branch, the input is $x_{t_0}=x_0+t_0\epsilon$ with $t_0=\sigma_{\min}$.
Since $t_0$ is the minimum noise level, $x_{t_0}$ remains close to the clean image, while keeping the input interface consistent with the diffusion parameterization. The lightweight decoder is trained to predict the clean target patches of $x_0$.
Specifically, the decoder receives the encoded visible tokens and learnable mask tokens inserted at the masked positions, and predicts the corresponding clean image patches.
The role of masking in MPG is to define a nontrivial self-supervised reconstruction task.
A high mask ratio forces the encoder to infer missing content from broader context, thereby strengthening the visual representations prior to generative fine-tuning.

\paragraph{Pretraining objective.}
MPG combines two complementary objectives. For notational clarity, we denote the clean prediction produced by the pretraining encoder--decoder pair as
\begin{equation}
    \hat{x}_0(t,m;\theta)
    =
    L_\theta(E_\theta(x_t,t;m)),
\end{equation}
where $m$ denotes the random mask pattern.
The first objective is a masked clean reconstruction loss at the smallest noise level $t_0=\sigma_{\min}$:
\begin{equation}
\mathcal{L}_{\mathrm{rec}}
=
\mathbb{E}_{x_0,\epsilon,m}
\left[
\left\|
M \odot
\left(
\hat{x}_0(t_0,m;\theta)-x_0
\right)
\right\|_2^2
\right],
\label{eq:rec_loss}
\end{equation}
where $M$ denotes the binary mask over patch positions and the loss is evaluated only on masked patches.
This objective anchors the encoder to clean-image semantic reconstruction while preserving the same noisy-input interface as the downstream diffusion model.

The second objective adapts the pretrained representation to diffusion trajectories.
The model is trained to produce consistent clean predictions from these two neighboring noise levels:
\begin{equation}
\mathcal{L}_{\mathrm{traj}}
=
\mathbb{E}_{x_0,\epsilon,t_n,m}
\left[
\left\|
M \odot
\left(
\hat{x}_0(t_n,m;\theta)
-
\mathrm{sg}\left[
\hat{x}_0(t_{n-1},m;\bar{\theta})
\right]
\right)
\right\|_2^2
\right],
\label{eq:traj_loss}
\end{equation}
where $\bar{\theta}$ denotes the stop-gradient parameters.
The full Stage-I objective is
\begin{equation}
\mathcal{L}_{\mathrm{pre}}
=
\lambda_{\mathrm{rec}}\mathcal{L}_{\mathrm{rec}}
+
\lambda_{\mathrm{traj}}\mathcal{L}_{\mathrm{traj}} .
\label{eq:pretrain_loss}
\end{equation}

\subsection{Stage II: Generative Fine-tuning}
\label{sec:finetune}

After pretraining, we discard the lightweight decoder $L_\theta$ and initialize a new, higher-capacity decoder $D_\theta$.
We then fine-tune the encoder--decoder pair $(E_\theta, D_\theta)$ end-to-end for conditional generation.
Following EPG~\citep{lei2025advancing}, we introduce residual connections between the encoder and decoder, and inject conditioning into the decoder via AdaLN modulation. To support class-conditional denoising, we prepend an additional zero embedding to the encoder's original positional embeddings. Moreover, we concatenate the class embedding and the noise-level embedding with the noisy image tokens, and feed the resulting sequence into the model as input tokens. We emphasize that patch masking is disabled in the generative fine-tuning stage.
We train under the EDM paradigm using the denoising objective
\begin{align}
\arg\min_{\theta}\ \mathbb{E}\Big[\lambda(t)\big\|D_\theta(E_\theta(x_t,t), y)- x_0\big\|^2\Big]
\label{eq:finetune_loss}
\end{align}
where $y$ denotes the class label and $\lambda(t)$ is the time-dependent weighting function.

In summary, we adopt a two-stage design to decouple representation learning from high-capacity generative modeling. In Stage I, the lightweight decoder prevents the pretraining objective from being dominated by decoder capacity and makes the encoder responsible for reconstructive and trajectory-level structure. In Stage II, the lightweight decoder is discarded and a stronger decoder is introduced for generation. This separation also enables a controlled comparison with EPG-style pretrain--finetune pipelines, where the main variable is the Stage-I self-supervised objective.

\subsection{Representation Analysis for Generative Transfer}
\label{sec:representation-analysis}
To better understand the transferability of learned representations, we analyze their sensitivity to hand-crafted augmentations and geometric changes during downstream fine-tuning.
We adopt Centered Kernel Nearest-Neighbor Alignment (CKNNA)~\citep{huh2024platonic, kornblith2019similarity}, a metric that compares local neighborhood structures across representation spaces.
CKNNA has also been employed in diffusion-based generative modeling to assess representation alignment between diffusion model features and pretrained visual representations, as demonstrated in REPA~\citep{yu2025representation} and REPA-E~\citep{leng2025repa}.

\paragraph{Patch-level CKNNA.}
Given two feature matrices $U$ and $V$ extracted from the same $B$ images, CKNNA measures the alignment of their local similarity structures. Let $\widetilde{K}_U$ and $\widetilde{K}_V$ denote their centered kernel matrices, and let $A_{ij}$ indicate whether sample $j$ belongs to the $k$-nearest neighbors of sample $i$ in both feature spaces, excluding self-neighbors. We define
\begin{equation}
\mathrm{CKNNA}_k(U,V)
=
\frac{
\langle A\odot\widetilde{K}_U,\,
A\odot\widetilde{K}_V\rangle_F
}{
\|A\odot\widetilde{K}_U\|_F
\|A\odot\widetilde{K}_V\|_F
},
\label{eq:cknna}
\end{equation}
where $\langle\cdot,\cdot\rangle_F$ denotes the Frobenius inner product. A higher score indicates stronger alignment of local representation geometry.
We compute CKNNA independently at each spatial patch position to avoid mixing features from unrelated locations. Let $Z_s(\mathcal{X})$ denote the encoder features of an evaluation image set $\mathcal{X}$ at patch position $s$, with $P$ spatial positions in total.

\paragraph{Augmentation invariance.}
We first examine how the pretrained representations respond to hand-crafted augmentations. Given an augmentation $\mathcal{T}$, we compare features extracted from the original and augmented views of the same images:
\begin{equation}
\mathcal{A}_{\mathrm{aug}}(\mathcal{T})
=
\frac{1}{P}
\sum_{s=1}^{P}
\mathrm{CKNNA}_k
\left(
Z_s(\mathcal{X}),
Z_s(\mathcal{T}(\mathcal{X}))
\right).
\label{eq:aug-cknna}
\end{equation}
Higher alignment indicates stronger preservation of local neighborhood geometry under the augmentation, reflecting greater augmentation invariance at the representation level.

\paragraph{Pretrain-to-finetune representation drift.}
We further investigate how pretrained representations change during downstream generative fine-tuning. For a target dataset $d$, we extract patch features from the same evaluation images using the encoder before and after Stage-II fine-tuning, denoted by $Z_s^{\mathrm{pre}}$ and $Z_s^{\mathrm{ft}}$, respectively. We define the representation drift as
\begin{equation}
\mathcal{D}_{d}
=
1-
\frac{1}{P}
\sum_{s=1}^{P}
\mathrm{CKNNA}_k
\left(
Z_s^{\mathrm{pre}}(\mathcal{X}_d),
Z_s^{\mathrm{ft}}(\mathcal{X}_d)
\right).
\label{eq:representation-drift}
\end{equation}
A lower drift indicates that the local neighborhood geometry learned during pretraining is better preserved after adaptation to the target distribution.

\paragraph{Noise consistency during pretraining.}
As a complementary diagnostic, we introduce Noise-Consistency CKNNA (NC-CKNNA) to evaluate representation consistency across adjacent noise levels during pretraining. Unlike the patch-level analyses above, NC-CKNNA measures one-sided neighborhood alignment between encoder \texttt{[CLS]} features, using the lower-noise representations as the reference. We aggregate these alignment scores across noise levels and analyze them alongside linear probing accuracy to characterize pretraining dynamics. The detailed formulation is provided in Appendix~\ref{app:nc-cknna}.

\section{Experiments}
We conduct a series of experiments to validate our pretraining model's scalability and transferability, analyze the link between representation geometry and generation performance.
\subsection{Experimental Setup}
\paragraph{Implementation details of the pretraining model.}
We adopt a ViT-Base encoder~\citep{dosovitskiy2021an} trained from scratch.

We choose the lightweight decoder depth based on an ablation study conducted with 390k pretraining steps on ImageNet-256 followed by 100k generative fine-tuning steps, as shown in Table~\ref{tab:decoder_block}.
Based on these results, we adopt an 8-block Transformer decoder with a hidden dimension of 512, resulting in a total of 111M parameters for the pretraining model.
We pretrain MPG on ImageNet at $256 \times 256$ resolution~\citep{deng2009imagenet}.
In the first-stage masked modeling on ImageNet, we use a masking ratio of 75\%. The masked formulation enables stable training with large batch sizes; accordingly, we use a batch size of 4096 and train for 600k steps. We use a relatively large reconstruction weight, $\lambda_{\mathrm{rec}}=616$, to ensure that the early-stage representation is first anchored to the clean semantic reconstruction objective at the smallest noise level.
It is chosen according to the discretization scale of the first noise interval where semantic alignment begins.
Empirically, this weighting prevents the trajectory-consistency objective from dominating before the encoder has learned a stable clean-image semantic representation, especially during the early phase of pretraining. We use a time-dependent consistency weight $\lambda_{\rm traj}(t) = \frac{1}{t_n - t_{n-1}}$.

\begin{table}[t]
    \begin{center}
    \caption{Ablation on the lightweight decoder depth. Default settings are highlighted in grey.}
    \label{tab:decoder_block}
    \begin{small}
    \begin{tabular}{lcccc}
    \toprule
    \textbf{LW-dec depth} & 1 & 2 & 4 & \cellcolor{gray!20}8 \\
    \midrule
    \textbf{FID} & 44.78 & 41.20 & 39.56 & 35.07 \\
    \bottomrule
    \end{tabular}
    \end{small}
    \end{center}
\end{table}

\paragraph{Implementation details of the generative decoder.}
Following the asymmetric design in EPG~\citep{lei2025advancing}, we widen the decoder in the generative model. We keep the decoder depth symmetric to the encoder to facilitate residual connections, while increasing the latent dimension from 768 to 1920 and setting $\texttt{num\_heads}=16$. This brings the total parameter count of the generative model to 789M. During generative fine-tuning, we disable masked modeling; therefore, we train with a smaller batch size (compared with the pre-train model) of 1024. For transfer, analysis, and ablation experiments, the denoising model is trained for 100k steps. Conversely, source-domain fine-tuning on ImageNet-256~\citep{deng2009imagenet} is conducted for 800 epochs to align with standard practices in pixel-space diffusion.

\paragraph{Evaluation.} We evaluate conditional generation on ImageNet-256. We report standard sample-quality and diversity metrics, including FID~\citep{heusel2017gans}, Inception Score (IS)~\citep{salimans2016improved}, Precision/Recall~\citep{kynkaanniemi2019improved}, together with sampling cost measured by the number of function evaluations (NFE). For transfer, scaling and ablation studies, we utilize the Euler deterministic sampler with 50 steps and report FID calculated on 10K generated samples without classifier-free guidance (CFG)~\citep{ho2021classifierfree} to ensure a fair comparison of representation scaling laws. For results on ImageNet-256, we adopt Interval-CFG~\citep{kynkaanniemi2024applying} where we use the recommended guidance interval $\sigma\in (0.19,1.61]$. 

\begin{table}[t]
\centering
\caption{\textbf{Cross-dataset transfer from ImageNet-pretrained encoders.}
MPG and EPG use the same encoder backbone and the same Stage-II finetuning protocol.
Lower FID is better.}
\label{tab:transfer_main}
\small
\begin{tabular}{@{}lcccc@{}}
\toprule
Dataset & EPG & MPG & Rel. Improv. & Setting \\
\midrule
CelebA-HQ~\citep{karras2017progressive} & 34.93 & \textbf{32.48} & \textbf{+7.0\%}  & Uncond. \\
CIFAR-10~\citep{krizhevsky2009learning} & 27.70 & \textbf{24.70} & \textbf{+10.8\%} & Cond. \\
Flowers-102~\citep{nilsback2008automated} & 103.71 & \textbf{89.70}  & \textbf{+13.5\%} & Cond. \\
LSUN-Bedroom~\citep{yu2015lsun} & 6.98  & \textbf{6.11}  & \textbf{+12.5\%} & Uncond. \\
LSUN-Church~\citep{yu2015lsun}  & 34.97 & \textbf{26.26} & \textbf{+24.9\%} & Uncond. \\
Places~\citep{zhou2014learning} & 23.42 & \textbf{17.34} & \textbf{+26.0\%} & Cond. \\
ADE20K~\citep{zhou2019semantic} & 93.16 & \textbf{79.24} & \textbf{+14.9\%} & Uncond. \\
\midrule
Average & 46.41 & \textbf{39.40} & \textbf{+15.1\%} & -- \\
\bottomrule
\end{tabular}
\end{table}

\subsection{Main Results: Cross-Dataset Generative Transfer}
We first evaluate the central question of this work: whether a pixel-space pretrained encoder can be transferred to generative datasets whose visual statistics differ from the source domain. 
We consider seven target datasets covering low-resolution natural images, fine-grained categories, faces, indoor/outdoor scenes, and complex layouts. These datasets serve as controlled stress tests for representation transfer under distribution shift. Notably, since several target datasets do not provide categorical labels, we evaluate all models without classifier-free guidance (CFG), reporting the direct diffusion sampling results to ensure a strict and fair comparison of the learned representations. For a fair comparison, MPG and EPG use the same ViT-B encoder backbone and the same Stage-II finetuning protocol. The only intended difference is the Stage-I self-supervised objective: contrastive augmentation-based pretraining for EPG versus masked reconstruction and trajectory consistency for MPG. 

Table~\ref{tab:transfer_main} reports the main cross-dataset transfer results. MPG improves FID on all seven targets, with particularly large gains on fine-grained or scene-centric datasets. To provide a visual intuition for these improvements, qualitative comparisons of the generated samples are presented in Figure \ref{fig:teaser}. These results indicate that removing hand-crafted augmentation design and preserving reconstruction-oriented spatial cues can improve transfer robustness in pixel-space diffusion. Furthermore, to explicitly isolate the contributions of our design choices, we provide a focused component ablation in Appendix Table~\ref{tab:transfer_ablation}. This analysis confirms that both the reconstruction-oriented masked modeling (predicting clean images) and the trajectory-level representation alignment are crucial drivers for the observed transfer gains.

\begin{table}[t]
    \caption{\textbf{System-level comparison on ImageNet-256 with CFG.}}
    \label{tab:imagenet256}
    \begin{center}
    \begin{small}
    \begin{tabular}{@{}l c c c c c  c c c@{}}
        \toprule
         Model & FID$\downarrow$ & IS$\uparrow$ & Precision$\uparrow$ & Recall$\uparrow$  & Epochs & \#Params \\
         \midrule
         ADM~\citep{dhariwal2021diffusion} & 3.94 & 215.8 & 0.83 & 0.53  & 963  & 673M  \\
         FARMER~\citep{zheng2025farmer}    & 3.60 & 269.2 & 0.81 & 0.51  & 320  & 1.9B \\
         RIN~\citep{jabri2023scalable}     & 3.42 & 182.0 &   -  &   -   & 480  & 410M \\
         SiD~\citep{hoogeboom2023simple}   & 2.44 & 256.3 &   -  &   -   & 800  & 2.46B  \\
         MaskDiT~\citep{zheng2023fast}     & 2.28 & 276.5 & 0.80 & 0.61  & 1600 & 675M \\
         PixNerd-XL/16(Euler-50)~\citep{wang2025pixnerd} & 2.29 & 303.0 & 0.80 & 0.59  & 160 & 700M \\
         JiT-H/16~\citep{li2025back} & 1.86 & 303.4 & 0.78 & 0.62  & 600 & 953M \\
         EPG-XXL/16~\citep{lei2025advancing} & 1.87 & 287.6 & 0.80 & 0.63  & 800 & 789M \\
        \midrule
        \textbf{MPG} & 2.21 & 236.1 & 0.81 & 0.59 &  800 & 789M \\ 
     \bottomrule
    \end{tabular}
    \end{small}
    \end{center}
\end{table}

\subsection{Source-Domain ImageNet-256 Generation}
We next evaluate MPG on ImageNet-256 to verify its compatibility with large-scale source-domain generation. As shown in Table \ref{tab:imagenet256}, with an FID of 2.21, MPG demonstrates competitive performance among pixel-space models and slightly outperforms the latent-space competitor MaskDiT and pixel-space competitor PixNerd. While there remains a gap compared to the absolute state-of-the-art source-domain generators like JiT-H and EPG-XXL, our work successfully validates the viability of transferable generative pretraining in pixel space. More importantly, it paves the way for future scaling: integrating MAE-style generative pretraining with highly efficient architectures like JiT could potentially yield scalable models with exceptional source-domain generation and downstream transfer abilities. 

\begin{figure}[t]
    \centering
    \includegraphics[width=\linewidth]{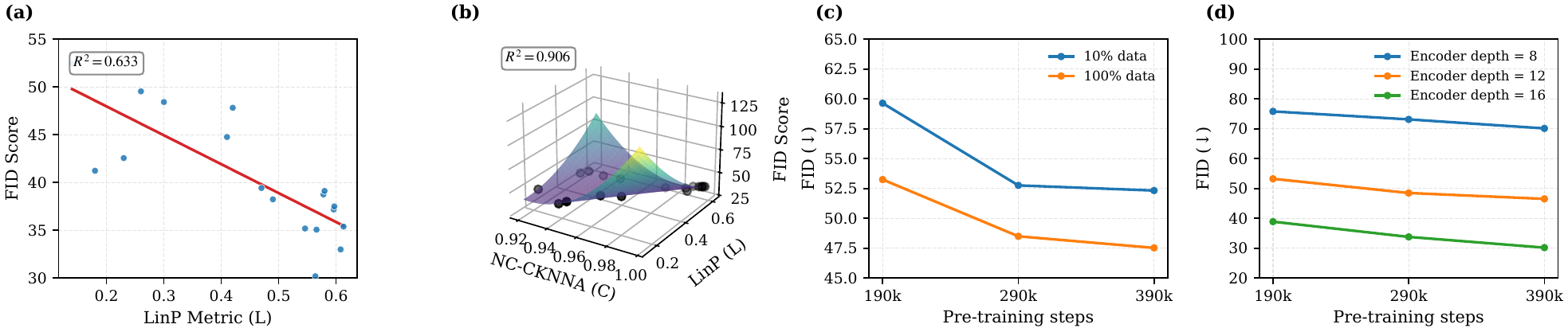}
    \caption{
    Pretraining diagnostics and controlled scaling within the ImageNet-256 regime.
    }
    \label{fig:diag_scaling}
\end{figure}

\begin{table}[t]
  \caption{Augmentation sensitivity of pretrained patch representations on Flowers-102, measured using patch-level CKNNA.}
  \label{tab:aug_cknna}
  \centering
  \small
  \setlength{\tabcolsep}{4pt}
  \begin{tabular}{@{}llrrr@{}}
    \toprule
    Augmentation & Property probed & EPG & MPG & Rel. drop (\%) \\
    \midrule
    Color jitter (weak)   & Color & 0.8159 & 0.7690 & 5.75 \\
    Color jitter (medium) & Color & 0.7002 & 0.6000 & 14.31 \\
    Color jitter (strong) & Color & 0.5268 & 0.3524 & 33.11 \\
    Gaussian blur ($\sigma=1.0$) & Texture & 0.7871 & 0.7492 & 4.82 \\
    Grayscale ($p=0.2$) & Chromatic information & 0.8501 & 0.8027 & 5.58 \\
    Solarize ($p=0.2$) & Photometric intensity structure & 0.8373 & 0.7736 & 7.61 \\
    Crop (scale $[0.08,1]$) & Spatial structure & 0.3220 & 0.2958 & 8.14 \\
    \bottomrule
  \end{tabular}

  \vspace{3pt}
  {\footnotesize\emph{Note:} Rel. drop $=100\times(\mathrm{EPG}-\mathrm{MPG})/\mathrm{EPG}$. Higher CKNNA indicates stronger augmentation invariance.}
\end{table}

\begin{table}[t]
  \caption{Pretrain-to-finetune patch-geometry drift across seven target datasets.}
  \label{tab:patch_drift}
  \centering
  \small
  \setlength{\tabcolsep}{10pt}
  \begin{tabular}{@{}lcc@{}}
    \toprule
    Target dataset & EPG drift $\downarrow$ & MPG drift $\downarrow$ \\
    \midrule
    CelebA-HQ~\citep{karras2017progressive}
      & $0.7233 \pm 0.0371$
      & $\mathbf{0.7002 \pm 0.0333}$ \\
    CIFAR-10~\citep{krizhevsky2009learning}
      & $0.8050 \pm 0.0141$
      & $\mathbf{0.7679 \pm 0.0319}$ \\
    Flowers-102~\citep{nilsback2008automated}
      & $0.8549 \pm 0.0339$
      & $\mathbf{0.7396 \pm 0.0391}$ \\
    LSUN-Bedroom~\citep{yu2015lsun}
      & $0.7534 \pm 0.0210$
      & $\mathbf{0.6424 \pm 0.0271}$ \\
    LSUN-Church~\citep{yu2015lsun}
      & $0.7874 \pm 0.0256$
      & $\mathbf{0.6386 \pm 0.0249}$ \\
    Places~\citep{zhou2014learning}
      & $0.7539 \pm 0.0220$
      & $\mathbf{0.6688 \pm 0.0464}$ \\
    ADE20K~\citep{zhou2019semantic}
      & $0.8210 \pm 0.0243$
      & $\mathbf{0.7978 \pm 0.0445}$ \\
    \bottomrule
  \end{tabular}
\end{table}

\subsection{Representation Analysis of Generative Transfer}
\label{sec:representation_analysis}

To better understand the transferability of MPG, we conduct complementary analyses of augmentation invariance and representation changes during downstream fine-tuning using patch-level CKNNA, as defined in Section~\ref{sec:representation-analysis}.

\paragraph{Augmentation invariance.}
We first examine how pretrained representations respond to hand-crafted augmentations on Flowers-102. For each augmentation, we measure the local representation alignment between original and augmented images using the same spatial patch positions.
As shown in Table~\ref{tab:aug_cknna}, augmentation-based pretraining consistently exhibits higher CKNNA across all tested transformations. 
These results indicate that MPG retains greater sensitivity to augmentation-induced visual changes, supporting our motivation to avoid imposing predefined invariances during pretraining.

\paragraph{Representation retention during fine-tuning.}
We further investigate how pretrained representations evolve during downstream generative fine-tuning. Using identical evaluation images and feature extraction settings, we measure the change in local representation geometry between Stage-I and Stage-II encoders across seven target datasets.
We report the mean and standard deviation of patch-geometry drift across repeated evaluation subsets.
As shown in Table~\ref{tab:patch_drift}, MPG exhibits lower representation drift than augmentation-based pretraining on all seven datasets. This suggests that MPG better preserves its pretrained local representation geometry during adaptation to different target distributions.
These findings are consistent with its stronger cross-dataset generation performance, providing additional evidence for the benefits of augmentation-free pretraining.

\paragraph{Pretraining dynamics.}
As a complementary analysis, we examine the relationship between representation consistency and downstream generation performance using NC-CKNNA and linear probing (LinP).
Figure~\ref{fig:diag_scaling}(a) shows that LinP is associated with downstream FID, while Figure~\ref{fig:diag_scaling}(b) further considers noise-level representation consistency through NC-CKNNA.
A descriptive fit combining both diagnostics achieves $R^2=0.906$, compared with $R^2=0.633$ for LinP alone on the observed configurations.
Although neither metric consistently improves monotonically during pretraining, their joint analysis provides a complementary view of semantic separability and representation consistency across noise levels.
We emphasize that this fitted relationship characterizes the observed configurations rather than providing a general predictor of generation quality.

\subsection{Controlled Scaling within the ImageNet Pretraining Regime}
Finally, we examine whether the proposed Stage-I objective remains effective under controlled increases in pretraining data and encoder capacity. 
We emphasize that this experiment is not intended to establish a universal scaling law for pixel-space diffusion. 
Instead, it evaluates a narrower question: within the ImageNet-256 pretraining regime, does masked generative pretraining continue to benefit from more data and a larger encoder when the downstream finetuning protocol is kept fixed?

Figure~\ref{fig:diag_scaling}(c,d) summarizes the results. 
Increasing the pretraining data fraction from ImageNet-10\% to the full ImageNet training set improves downstream FID under the same finetuning setup, suggesting that MPG benefits from broader source-domain coverage. 
Increasing the encoder depth also improves downstream FID at comparable pretraining budgets, indicating that the masked reconstruction and trajectory-consistency objectives remain compatible with larger encoder capacities.
These results show that MPG does not saturate under the data and model sizes considered in our experiments. 
Verifying whether the same trend holds beyond ImageNet-scale pretraining, larger datasets, or different source domains remains an important direction for future work.

\section{Discussion and Conclusion}
We present MPG, an augmentation-free masked pretraining framework for transferable pixel-space diffusion. By replacing contrastive augmentations with masked reconstruction and trajectory consistency, MPG enables robust encoder transfer across diverse generative datasets. We also introduce NC-CKNNA, a trajectory-level diagnostic metric that complements semantic probes to efficiently evaluate complex pretraining dynamics.

Empirically, MPG presents a trade-off: while it consistently improves cross-dataset transfer performance over EPG-style baselines, its source-domain generation quality on ImageNet-256 does not yet match heavily optimized models like EPG-XXL. However, we argue that transfer robustness — adapting without hand-crafted augmentations—is the primary goal of the pretrain-finetune paradigm. Integrating MPG with specialized architectures like JiT or PixelDiT holds promise for closing this gap, potentially yielding models that excel in both source-domain synthesis and cross-dataset transfer.

\begin{ack}
\textbf{Funding.}
This work was conducted during the first author's internship
at AMAP, Alibaba Group, with research support from AMAP,
Alibaba Group.

\textbf{Competing Interests.}
The authors declare no additional competing interests beyond
the affiliations and support disclosed in this paper.
\end{ack}

\bibliographystyle{plainnat}
\bibliography{ref.bib}

\newpage
\appendix
\onecolumn
\section{The Use of Large Language Models (LLMs)}
To enhance the clarity and readability of this work, we utilized DeepSeek\footnote{https://www.deepseek.com} for language refinement in several sections (e.g., abstract and introduction) of the manuscript. The tool’s suggestions were reviewed and edited to ensure technical accuracy and alignment with the paper’s scientific content.

\section{Implementation Details}

\subsection{Baseline methods}
\label{sec:baseline_implementation}
As shown in Table~\ref{tab:network_config}, we introduce the implementation details for baseline method used in Table~\ref{tab:transfer_main} and Table~\ref{tab:transfer_ablation}. We use the official checkpoint of pre-trained EPG encoder from~\citet{lei2025advancing}. Its encoder shares the same architecture as MPG and is pre-trained with a batch size of 4096 for 600k steps.
\begin{table}[h!]
\begin{center}
\caption{Network configurations in transfer experiments. Encoder and decoder settings are separated by comma.}
\begin{small}
\label{tab:network_config}
\begin{tabular}{c c c c c}
\toprule
     Model & Blocks & Dim & Heads & Params \\
\midrule
     EPG & 12, 12 & 768, 768 & 12, 12 & 228M \\
     MPG & 12, 12 & 768, 768 & 12, 12 & 228M \\
\bottomrule
\end{tabular}
\end{small}
\end{center}
\end{table}

Table~\ref{tab:in256_network_config} summarizes the network configurations used for ImageNet-256 source-domain pre-training and generative fine-tuning.
The encoder architecture is kept consistent across the two stages to ensure that the representation learned during self-supervised pre-training can be directly transferred to diffusion fine-tuning.
In Stage-I, MPG adopts an asymmetric ViT architecture with a lightweight decoder, following the common design principle of masked image modeling: the decoder has limited capacity so that the encoder is encouraged to learn reconstructive and trajectory-level visual representations.
After pre-training, the lightweight decoder is discarded.
Stage-II initializes the encoder from the pretrained weights and attaches a higher-capacity generative decoder for EDM-style diffusion training.
This two-stage configuration allows us to separate the effect of the pre-training objective from the capacity of the final generative model.

\begin{table}[t]
\centering
\caption{\textbf{Network configurations used for ImageNet-256 source-domain pre-training and generative fine-tuning.}
We report the architecture settings used in the two-stage MPG pipeline.
For each stage, encoder and decoder configurations are separated by commas.}
\label{tab:in256_network_config}
\small
\begin{tabular}{@{}llcccc@{}}
\toprule
Stage & Model & Blocks & Dim & Heads & Params \\
\midrule
\makecell[l]{Stage-I pre-training}
& MPG-Pretrain
& 12, 8
& 768, 512
& 12, 8
& 111M \\
\makecell[l]{Stage-II fine-tuning}
& MPG
& 12, 12
& 768, 1920
& 12, 16
& 789M \\
\bottomrule
\end{tabular}
\end{table}

\subsection{Implementation details}
\label{sec:hyperparameters}
\textbf{Data pre-processing.} We pre-process ImageNet dataset by center-cropping images into 256$\times$256 and save images in lossless PNG format.

\textbf{Training settings. } We adopt the definition of SDEs and the time discretization strategy from EDM~\citep{karras2022elucidating}. The time horizon is divided into $N$ non-overlapping intervals, where each interval endpoint $n$ is mapped to discretized time step (or noise level) via the following equation 
\begin{equation}
    t_n = (\sigma_{min}^{1/\rho} + \frac{n}{N-1}(\sigma_{max}^{1/\rho}-\sigma_{min}^{1/\rho}))^{\rho}, \quad\text{with}\quad n\in[0,N-1].
\end{equation}
Here, $\sigma_{max}=80,\sigma_{min}=0.002, \rho=7$, $N$ is total discretization step.

We consider our pre-training as a combination of representation learning~\citep{he2022masked} and consistency training~\citep{song2023improved}.
Built on top of these, we adopt the hyperparameters used in our ImageNet-256 experiments, as detailed in \ref{tab:experiment_sde_settings} and \ref{tab:hyper_settings}.

\subsection{Component Ablation}
\label{app:component_ablation}

\begin{table}[t]
    \centering
    \caption{Component ablation on Flowers-102 after 50K steps of generative fine-tuning.}
    \label{tab:transfer_ablation}
    \small
    \begin{tabular}{@{}lc@{}}
        \toprule
        Stage-I initialization & FID $\downarrow$ \\
        \midrule
        No pretraining             & 108.28 \\
        EPG                        & 112.44 \\
        Pure masked reconstruction & 104.76 \\
        MPG                        & \textbf{97.83} \\
        \bottomrule
    \end{tabular}
\end{table}

To assess the contributions of masked reconstruction and trajectory consistency, we conduct a controlled ablation on Flowers-102 under a reduced fine-tuning budget of 50K steps. All variants follow the same Stage-II fine-tuning and evaluation protocol, with FID computed against the same held-out test-reference statistics used in the main transfer experiments. Pure masked reconstruction adopts an MAE-style objective on clean images, while MPG additionally enforces consistency between masked clean-image predictions at adjacent noise levels.

As shown in Table~\ref{tab:transfer_ablation}, pure masked reconstruction improves FID over training from scratch (104.76 vs. 108.28), while MPG further reduces FID to 97.83, outperforming both pure masked reconstruction and EPG (112.44). These results suggest that trajectory consistency provides additional benefits beyond masked reconstruction alone. The MPG advantage over EPG is also maintained after 100K fine-tuning steps (89.70 vs. 103.71), consistent with the main transfer results.

\subsection{Broader impacts.}
\label{app:broaderimpacts}
This work studies reusable pixel-space diffusion pretraining. Its potential positive impact lies in reducing the cost of training generative models on downstream datasets and improving transfer robustness. However, improvements in image generation and transferability may also be misused to produce misleading synthetic images or other harmful visual content. Since this paper does not release a pretrained generator or a new scraped dataset, the immediate release risk is limited; if model checkpoints are released in the future, appropriate usage guidelines and release safeguards should be considered.

\begin{table}[h]
    \centering
    \caption{Our pre-training and fine-tuning diffusion settings. $\dagger$: In denoising training, we first sample $t$ from a continuous lognormal distribution and then map it to the nearest discrete value $t_n$. $^\ddagger$: the denoiser predicts clean image $\mathbf{x}$ at different noise levels. }
    \label{tab:experiment_sde_settings}
    \begin{tabular}{c c c }
        \toprule
         & Pre-training & Denoising Training  \\
        \midrule
         Total discretization steps N & from 20 to 1280 & 1280  \\
         Weighting $\lambda(t)$ & $\frac{1}{t_n-t_{n-1}}$ & $\frac{1}{t_n-t_{n-1}}$ \\
         Preconditioning & $1/\sqrt{t_n^2+\sigma_{data}^2}$ & $1/\sqrt{t_n^2+\sigma_{data}^2}$ \\
         Time condition &  $c(t)=1000*\frac{1}{4}\ln t$ & $c(t)=1000*\frac{1}{4}\ln t$  \\
         Noise Sampling & $t_n\sim$ lognormal$(-0.4, 1.6)^\dagger$ & $ t_n\sim$ lognormal$(-1.2, 1.6)^\dagger$\\
         Training objective & Eq. \eqref{eq:pretrain_loss} & Eq. \eqref{eq:finetune_loss}  \\
         Model parameterization & - & $\mathbf{x}$-prediction$^\ddagger$ \\
        Shifting of noise level & image size/64 & image size/64  \\
         \bottomrule
    \end{tabular}
\end{table}

\begin{table}[h!]
\centering
\caption{Hyper-parameters.}
\label{tab:hyper_settings}
\begin{tabular}{c c c}
\toprule
 & Pretraining & Fine-tuning \\
\midrule
  Bs   & 4096 & 1024\\
  Training steps & 600k &1000k \\
  Lr  & 6e-4, Cosine Decay & 1e-4 \\
  Optimizer & AdamW(0.90, 0.95)  & AdamW(0.9, 0.999) \\
  Wd & 0.05 & 0.05 \\
 \bottomrule
\end{tabular}
   
\end{table}

\section{Details of NC-CKNNA}
\label{app:nc-cknna}

This appendix provides the formulation and implementation details of Noise-Consistency CKNNA (NC-CKNNA), a complementary diagnostic for analyzing representation consistency across noise levels during pretraining. Building on CKNNA-style local kernel alignment~\citep{huh2024platonic,leng2025repa}, we adopt a one-sided neighborhood mask to measure how local representation geometry is preserved across adjacent noise levels.

\subsection{Noise-conditioned features and reference neighborhoods}

Given a batch of $B$ clean images $\{x_i\}_{i=1}^{B}$, we construct noisy samples at discrete noise levels $\{t_n\}_{n=0}^{K-1}$:
\begin{equation}
x_{t_n}^{(i)} = x_i + t_n\epsilon_i,
\qquad \epsilon_i \sim \mathcal{N}(0,I),
\end{equation}
where the same noise realization $\epsilon_i$ is shared across noise levels for each image.

We extract the encoder's \texttt{[CLS]} features and apply $\ell_2$ normalization to obtain $r_n(x_i)\in\mathbb{R}^D$. The feature matrix and its corresponding kernel matrices are defined as
\begin{equation}
\begin{aligned}
R_n &= [r_n(x_1),\ldots,r_n(x_B)]^\top,\\
K_n &= R_nR_n^\top,\\
\widetilde{K}_n &= HK_nH,
\quad H=I-\frac{1}{B}\mathbf{1}\mathbf{1}^\top.
\end{aligned}
\end{equation}

For each anchor $i$, we identify its $k$ nearest neighbors $\mathcal{N}_k^{(n-1)}(i)$ using the uncentered cosine similarities $K_{n-1}$, excluding self-neighbors. We then construct a one-sided reference mask:
\begin{equation}
A_{ij}^{(n-1)}
=
\mathbb{I}\left[
j\in\mathcal{N}_k^{(n-1)}(i)
\right].
\label{eq:teacher-mask}
\end{equation}
This mask fixes the neighborhoods defined by the lower-noise representations, allowing us to examine their preservation at the next higher noise level.

\subsection{One-sided neighborhood alignment}

Using the same reference mask for both centered kernel matrices, we define
\begin{equation}
\mathrm{NCCKNNA}_{n}
=
\frac{
\left\langle
\widetilde{K}_{n-1}\odot A^{(n-1)},
\widetilde{K}_{n}\odot A^{(n-1)}
\right\rangle_F
}{
\left\|\widetilde{K}_{n-1}\odot A^{(n-1)}\right\|_F
\left\|\widetilde{K}_{n}\odot A^{(n-1)}\right\|_F
}.
\label{eq:nc-cknna-cknna}
\end{equation}
Here, $\odot$ denotes element-wise multiplication and $\langle\cdot,\cdot\rangle_F$ denotes the Frobenius inner product. Unlike standard CKNNA, which considers neighborhoods from both representation spaces, NC-CKNNA fixes the lower-noise neighborhoods as a reference. A higher score indicates better preservation of local similarity structures across adjacent noise levels.

\subsection{Aggregation and implementation details}

We aggregate the alignment scores across noise levels using a weighted average:
\begin{equation}
\mathrm{NCCKNNA}
=
\frac{
\sum_{n=1}^{K-1}\lambda_n
\mathrm{NCCKNNA}_{n}
}{
\sum_{n=1}^{K-1}\lambda_n
},
\qquad
\lambda_n=\frac{1}{t_n-t_{n-1}}.
\label{eq:nc-cknna-agg}
\end{equation}
Following the inverse step-size weighting in iCT~\citep{song2023improved}, this aggregation assigns greater weight to shorter noise-level intervals.

Unless otherwise stated, we use $B=1000$ evaluation images and $k=10$ nearest neighbors. Features are $\ell_2$-normalized before kernel construction. Self-neighbors are excluded, ties are broken deterministically, and a small numerical constant is added to the normalization denominator when necessary.

\section{Joint Analysis of Noise Consistency and Semantic Separability}
\label{app:coupled-model}

To further examine the relationship between pretraining representations and downstream generation quality, we analyze the interaction between noise-level consistency and semantic separability. Let $C$ denote the aggregated NC-CKNNA score and $L$ denote linear probing (LinP) accuracy. We use an empirical joint model to summarize their relationship with downstream FID:
\begin{equation}
\widehat{\mathrm{FID}}(C,L)
=
\phi(\alpha C+\beta L)
+
\lambda\left[L-(kC+b)\right]^2,
\label{eq:coupled-model}
\end{equation}
where $\phi(\cdot)$ is a low-degree polynomial, $\alpha$ and $\beta$ weight the two diagnostics, and $\lambda\geq 0$ controls the contribution of their deviation from an empirically fitted relation $L=kC+b$. The parameters are estimated from observed $(C,L,\mathrm{FID})$ triplets by minimizing the fitting error.

As illustrated in Figure~\ref{fig:diag_scaling}(b), the joint fit achieves an in-sample $R^2$ of 0.906, compared with 0.633 for the LinP-only fit. This suggests that considering both semantic separability and noise-level consistency provides a more complete description of the observed pretraining configurations. However, the fitted surface is intended solely as a descriptive analysis rather than a general predictor of downstream generation quality.

\section{Datasets for Cross-Dataset Transfer}
\label{app:datasets}

This appendix summarizes the seven downstream datasets used for cross-dataset generative transfer from an ImageNet-256 pre-trained checkpoint. Our goal is to test \emph{transfer robustness} under domain shift and dataset-scale variation, covering small fine-grained benchmarks (e.g., Flowers), human-centric imagery (CelebA-HQ), scene-centric distributions (Places), and complex structured layouts (ADE20K), as well as LSUN subsets with distinct spatial statistics (church/bedroom). These targets differ substantially from ImageNet in texture, object granularity, background complexity, and semantic organization, making them a useful stress-test for pretrain--finetune workflows in pixel-space diffusion.

\paragraph{Why these datasets for generative transfer.}
Compared with ImageNet-256, these datasets exhibit stronger distribution shift in at least one of the following aspects: (i) \emph{semantic granularity} (Flowers-102 contains fine-grained categories with subtle inter-class cues), (ii) \emph{domain specialization} (CelebA-HQ is face-centric and departs from ImageNet object-centric composition), (iii) \emph{global layout and scene structure} (Places and ADE20K emphasize scene-level organization and spatial arrangement), and (iv) \emph{dataset scale and diversity} (some targets are substantially smaller or more homogeneous).
Such shifts are precisely where EPG-style pretraining can be promising but also brittle.

In particular, contrastive pretraining pipelines often rely on handcrafted, dataset-agnostic augmentations to enforce invariances. Under distribution shift, these invariances can become misaligned with what downstream generative modeling requires: aggressive crops, color jitter, or distortions may remove or alter the dataset-specific cues that are crucial for faithful generation, especially on small or fine-grained targets. Moreover, the invariances induced by contrastive objectives can oversuppress nuisance variations differently across domains, leading to unstable finetuning behavior when the downstream dataset statistics depart from ImageNet. Our evaluation therefore focuses on whether augmentation-free, reconstruction-oriented pretraining improves transfer stability, and whether alignment/semantics signals can predict downstream behavior.

\paragraph{Data sources.}
CIFAR-10 is loaded via the standard \texttt{torchvision} dataset interface.
CelebA-HQ (256) is obtained from a Kaggle release.
All remaining datasets are downloaded from the Hugging Face (HF) datasets hub.
For reproducibility, we list the exact dataset identifiers used in our experiments:
ADE20K: \texttt{sezer12138/ade20k\_};
LSUN-Bedroom: \texttt{pcuenq/lsun-bedrooms};
Flowers-102: \texttt{nkirschi/oxford-flowers};
Places: \texttt{ljnlonoljpiljm/places365-256px};
LSUN-Church: \texttt{tglcourse/lsun\_church\_train}.
Unless otherwise stated, we use the full training split provided by these entries.

\begin{table}[t]
\caption{Downstream datasets for cross-dataset transfer.}
\label{tab:dataset-summary}
\centering
\small
\begin{tabular}{lccc}
\toprule
Dataset & Domain & Labels in release  \\
\midrule
CIFAR-10~\citep{krizhevsky2009learning} & natural images (objects) & yes (10 classes)  \\
Flowers-102~\citep{nilsback2008automated} & fine-grained flowers & yes (102 classes)  \\
CelebA-HQ 256~\citep{karras2017progressive} & faces (high quality) & attributes/IDs  \\
Places~\citep{zhou2014learning} & scenes & yes (365 classes)  \\
ADE20K~\citep{zhou2019semantic} & complex scenes/layouts & semantic labels  \\
LSUN-Church~\citep{yu2015lsun} & church exteriors & subset labels  \\
LSUN-Bedroom~\citep{yu2015lsun} & indoor bedrooms & IDs  \\
\bottomrule
\end{tabular}

\end{table}

\paragraph{Class labels and conditional transfer.}
All datasets listed below provide labels or metadata in their standard releases, but we \emph{only} use class-conditional generation on \textbf{CIFAR-10}, \textbf{Places}, and \textbf{Flowers-102}. The remaining targets are fine-tuned and evaluated in an unconditional generation setting.

\paragraph{Per-dataset notes.}
\textbf{CIFAR-10}~\citep{krizhevsky2009learning} contains small natural images across 10 object categories. It is commonly used to test transfer from large-scale pretraining to low-resolution targets. Its statistics (resolution, object scale, and backgrounds) differ from ImageNet-256, making it a useful probe for whether pretraining learns transferable structure beyond augmentation-induced invariances. We use class-conditional finetuning.

\textbf{Flowers-102}~\citep{nilsback2008automated} is a fine-grained dataset where category differences often rely on subtle texture and shape cues. This setting is especially sensitive to augmentation choices: invariances encouraged by contrastive objectives can suppress fine-grained details and lead to unstable generative finetuning on smaller targets. We use class-conditional finetuning.

\textbf{CelebA-HQ 256}~\citep{karras2017progressive} is a face-centric, high-quality dataset with strong domain specialization (portraits, aligned facial structure, consistent semantics). This distribution shift from ImageNet is substantial; stable transfer requires preserving structural cues rather than enforcing generic invariances. We fine-tune unconditionally.

\textbf{Places}~\citep{zhou2014learning} emphasizes scene semantics and global layout, differing from ImageNet's object-centric bias. This target tests whether pretraining captures spatial organization that benefits generation under scene-level distribution shift. We use class-conditional finetuning.

\textbf{ADE20K}~\citep{zhou2019semantic} contains complex scenes with diverse layouts and cluttered compositions. Although the dataset is often used for semantic segmentation, here it serves as a challenging generative target where spatial structure and scene composition matter. We fine-tune unconditionally.

\textbf{LSUN-Church} and \textbf{LSUN-Bedroom}~\citep{yu2015lsun} are large-scale scene datasets with distinct spatial statistics (outdoor architecture vs.\ indoor room structure). They probe transfer across scene types and test whether pretraining preserves geometry- and layout-related cues. We fine-tune unconditionally.

\end{document}